\documentclass{article}
\usepackage{amsthm}          
\newtheorem{proposition}{Proposition}
\usepackage{spconf,amsmath,graphicx}
\usepackage{spconf,amsmath,amssymb,amsthm,graphicx}
\usepackage{booktabs}
\usepackage{enumitem}
\setlist{nosep, leftmargin=14pt}

\usepackage{mwe} 
\newcommand{\ci}[2]{[#1,\,#2]}          
\newcommand{\finding}[1]{\smallskip\noindent\textbf{#1}}

\title{What Dice Misses: Small-Lesion Loss in Compressed Whole-Body PET/CT Segmentation}
\name{\parbox{\dimexpr\textwidth-12pt\relax}{\centering Marouane Tliba$^1$, Taifour Yousra$^1$,  Mohammed Oussama Benyahia$^1$,  Mohamed Amine Kerkouri$^1$, Nour Aburaed $^2$, Alessandro Bruno$^3$, Azeddine Beghdadi$^1$, Aladine Chetouani$^1$}}
\address{$^1$L2TI, Sorbonne Paris Nord, France \quad $^2$IULM Milan, Italy \quad $^3$ University of Dubai, UAE
\vspace{-0.3cm}}
\begin{document}
%
\maketitle
 
\begin{abstract}
Compressed segmentation networks are judged by a global overlap metric and a theoretical compute count, yet in oncologic PET/CT the error that matters clinically is a missed small lesion, which a volume-weighted score barely registers. We compressed a leakage-controlled ResEnc-L nnU-Net teacher to 50\% and 30\% of its multiply--accumulate operations (MACs) by structured pruning or by compact students trained from scratch, recovered every student with knowledge distillation (KD) under one protocol, and evaluated all models once on a sealed cohort of 304 FDG and PSMA studies (5{,}309 lesions) under an analysis frozen before the test set was opened. Pruning left Dice essentially unchanged ($+0.004$, $-0.017$) while recall for lesions below 1\,mL fell by $-0.045$ and $-0.084$ (Holm $p=0.0055$, $<0.001$); larger lesions were unchanged. We prove that the Dice change caused by missed lesions is bounded by their share of tumour volume, which is 1.8\% here although they are 38\% of all lesions. Under the short recovery schedule, inherited teacher weights had a far larger effect on small-lesion preservation than the channel-selection criterion ($+0.232$ vs.\ $-0.003$), whereas the same compact architecture trained for the full schedule without KD matched the teacher at half the MACs. Halving the MACs sped the GPU up $1.28\times$ but a whole study only $1.07\times$; peak memory fell by 33\%. Compressed PET/CT segmenters should be reported beyond Dice and MACs: by lesion size, error volume, and measured runtime and memory.
Code available at: https://github.com/mtliba/beyond-dice-petct.git
\end{abstract}


\section{Introduction}
\label{sec:intro}
Whole-body PET/CT lesion segmentation supports tumour detection, lesion counting and quantitative assessment of tumour burden, including total metabolic tumour volume (TMTV). The autoPET challenges have produced strong FDG and PSMA segmenters, with residual-encoder nnU-Nets among the leading approaches~\cite{gatidis2022,rokuss2024,isensee2021}, but these are large 3D networks: the ResEnc-L of LesionTracer~\cite{rokuss2024} has 102.4\,M parameters and needs 2427\,GMAC per $192^3$ patch. Structured pruning~\cite{molchanov2017} and knowledge distillation (KD)~\cite{hinton2015} are the established remedies, and the compressed model is then judged by one global segmentation metric, most often Dice, and one theoretical measure, parameter count or MACs.

Both yardsticks can overlook clinically relevant failure. Dice is a volume-weighted overlap dominated by the largest lesions~\cite{maierhein2024}, so a compressed model can keep its Dice while losing lesion-level sensitivity; compression is known to concentrate its damage on difficult examples with little change in aggregate accuracy~\cite{hooker2019}. Whole-body PET/CT is an extreme case: a study may hold over a hundred lesions, from hundreds of millilitres down to sub-millilitre deposits that can be clinically relevant yet barely move Dice or TMTV. Efficiency has the same mismatch: MACs are a proxy whose translation into runtime and memory depends on the hardware and on a pipeline that compression does not touch.

We study these questions with a leakage-controlled ResEnc-L teacher and physically compressed students at 50\% and 30\% MAC retention, comparing channel-selection criteria, matched architectures with inherited or random initialisation, and a uniformly narrowed compact network, under one recovery protocol and a single evaluation on a sealed 304-study cohort with a pre-specified analysis. We propose no compression algorithm; we ask what compression preserves, what it degrades, and whether conventional evaluation reveals it. (i)~We show that structured compression leaves Dice unchanged while significantly reducing recall for lesions below 1\,mL, and we prove why: the Dice change caused by missed lesions is bounded by their volume fraction, which is 1.8\% here. (ii)~With matched controls we show that, under a short recovery budget, inherited teacher weights have a much larger effect than the channel-selection criterion, whereas the compact architecture trained for the full schedule recovers teacher-level performance. (iii)~We complement MACs with measured GPU time, study runtime and peak memory, showing that MAC reduction only partially reflects deployment efficiency.

\section{Materials and methods}
\label{sec:methods}

\subsection{Data, teacher and leakage control}
AutoPET~III FDG and PSMA studies~\cite{gatidis2022,jeblick2026,fdat2026} with manual lesion masks were split by patient into 1120 training, 187 development (all selection decisions) and 304 sealed test studies: 152 FDG studies from 141 patients (78 lesion-positive) and 152 PSMA studies from 97 patients (141 positive), with 1270 and 4039 ground-truth lesions, of which 523 and 1515 are smaller than 1\,mL. Because the public LesionTracer checkpoints were trained on all autoPET~III studies, the teacher (nnU-Net ResEnc-L with CT and PET-SUV inputs, trained with the LesionTracer recipe~\cite{rokuss2024}) was retrained from random initialisation on the training partition only (375{,}000 steps). The split manifest was hashed, test rows were inaccessible to every loader until a freeze document (models, checkpoint hashes, metrics, primary comparisons, statistics) had been committed, and the test cohort was evaluated once.

\subsection{Compression and recovery}
A student $f_S$ must satisfy $C(f_S)\le\rho\,C(f_T)$, $\rho\in\{0.5,0.3\}$, where $C$ counts convolution MACs for a $192^3$ patch. Channels are partitioned into dependency-consistent spaces (residual additions, skip concatenations and the output heads tie channels together); pruning greedily removes the channel groups with the smallest importance per saved MAC until the budget is met, then physically rebuilds every tensor. Importance is either the first-order Taylor expansion of the loss~\cite{molchanov2017} on a balanced calibration set of 96 patches, or uniformly random (same cost and dependency machinery, uninformed criterion). Five student families share one architecture class and one recovery protocol: \textbf{Taylor-50}, \textbf{Taylor-30} and \textbf{Random-50} (random channels) inherit the teacher's retained weights; \textbf{Random-50 scratch} uses the identical layouts with random weights; \textbf{Uniform-50 scratch} applies one width ratio to every space, with random weights. Random-50 vs.\ Random-50 scratch isolates weight inheritance at a fixed architecture; Taylor-50 vs.\ Random-50 isolates the selection criterion. All students are trained for 10{,}000 steps (AdamW, lr $10^{-4}$, cosine decay, batch 3, patch $192^3$) with the teacher's nnU-Net pipeline and the loss $\mathcal{L}_{\text{seg}}+\lambda_K\tau^2\,\mathrm{KL}(\sigma(z_T/\tau)\,\|\,\sigma(z_S/\tau))$, $\lambda_K=0.5$, $\tau=2$~\cite{hinton2015}, the frozen teacher run online on the same patch; the final checkpoint is used; Taylor-50, Random-50 and Random-50 scratch were trained with two seeds and their per-study metrics averaged. This budget is 2.7\% of the teacher's training, a deliberately short recovery regime. One post-hoc control, added after the freeze and outside the primary family, trains the Uniform-50 architecture from random initialisation with the teacher's own recipe (150{,}000 steps, no KD, single seed).

\subsection{Lesion-level evaluation and statistics}
Lesions are 26-connected components, matched one-to-one by maximising total IoU (Hungarian algorithm); a lesion counts as detected at IoU$\ge0.1$ (any-overlap and IoU$\ge0.25$ as sensitivity analyses). Strata were fixed before any test result: small $<1$\,mL, medium 1--10\,mL, large $>10$\,mL. Per-study recall $R_b(s)$ in stratum $b$ lets each study count equally irrespective of its lesion count, with uncertainty clustered by patient; the estimand is $\Delta_b=\mathbb{E}_s[R_b^A(s)-R_b^B(s)]$ over studies with lesions in $b$. We also report Dice and false-negative (FN) volume on lesion-positive and false-positive (FP) volume on lesion-negative studies, and efficiency (GPU sliding-window time, complete-study wall-clock, peak GPU memory) measured once under a frozen protocol on one A100 80GB PCIe (fp16, batch 1). Paired differences carry patient-clustered bootstrap CIs (10{,}000 draws, 95\% percentile). Five comparisons of $\Delta_{\text{small}}$ were predeclared as the primary family (Taylor-50 vs.\ Random-50; Random-50 vs.\ Random-50 scratch; Taylor-50, Taylor-30 and Uniform-50 scratch vs.\ teacher), tested with Wilcoxon signed-rank tests on per-patient means and Holm-adjusted; all else is descriptive.

\subsection{Why Dice under-reacts to missed small lesions}
\begin{figure*}[t]
\centering
\includegraphics[width=0.82\textwidth]{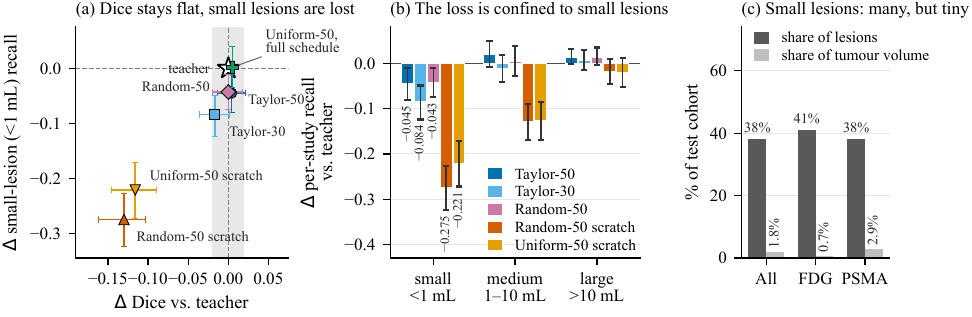}
\caption{Paired differences vs.\ the teacher on the sealed test cohort (304 studies; 95\% patient-clustered bootstrap CIs). (a)~$\Delta$Dice against $\Delta$small-lesion recall; grey band: $|\Delta\text{Dice}|\le0.02$. Pruned models stay in the band while losing small lesions; the full-schedule compact control (post-hoc, small-recall CI only) sits on the teacher. (b)~$\Delta$recall by lesion size: the loss concentrates below 1\,mL. (c)~Share of small lesions by count and by volume (premise of Proposition~1).}
\label{fig:main}
\end{figure*}

\begin{proposition}
Let $D(P,G)=2|P\cap G|/(|P|+|G|)$ and let $S\subseteq G$ be ground-truth voxels disjoint from $P$. Then
$0\le D(P\cup S,G)-D(P,G)\le 2|S|/(|P|+|G|)$.
\end{proposition}
\begin{proof}
With $a=2|P\cap G|$, $b=|P|+|G|$, $g=|S|$, adding $S$ raises intersection and denominator by $g$: $\frac{a+2g}{b+g}-\frac{a}{b}=\frac{g(2b-a)}{b(b+g)}$, which is non-negative because $2b-a\ge b>0$, and at most $\frac{2g}{b}$ because $\frac{2b-a}{b+g}\le2$.
\end{proof}
If $|P|\approx|G|$, missing \emph{all} small lesions of a study changes its Dice by at most about $V_{\text{small}}/V_G$ while its small-lesion recall drops from 1 to 0. On the test cohort small lesions are 38\% of all lesions but 1.8\% of tumour volume (Fig.~\ref{fig:main}c), and 2.8\% of lesion volume in the median study that has them (90th percentile 25.3\%): losing all of them moves Dice by a few hundredths at most, inside the between-model noise of Table~\ref{tab:main}, while small-lesion recall collapses.

\begin{table*}[t]
\centering
\caption{Sealed test cohort (152 FDG, 152 PSMA). Efficiency measured on one A100 80GB (MAC/parameter retention, GPU and whole-study speed-up, peak memory); Dice, recall by lesion size, lesion F1 and FN volume on lesion-positive studies; FP volume on lesion-negative studies; differences vs.\ the teacher with 95\% patient-clustered CI ($^\dagger$: Holm $p<0.01$, predeclared family). Primary students: 10\,000-step KD recovery, (T) = teacher-initialised, two-seed models averaged; bold: best primary student per column. Last row: single-seed post-hoc full-schedule control without KD.}
\label{tab:main}
\scriptsize
\setlength{\tabcolsep}{2.6pt}
\renewcommand{\arraystretch}{1.0}
\begin{tabular}{l ccccc c ccc cc c cc c r}
\toprule
 & \multicolumn{5}{c}{Efficiency} & & \multicolumn{3}{c}{Recall by size} & \multicolumn{2}{c}{Small recall} & & FN & FP & $\Delta$ Dice & $\Delta$ small recall\\
\cmidrule(lr){2-6}\cmidrule(lr){8-10}\cmidrule(lr){11-12}
Model & MAC & Param & GPU$\times$ & Study$\times$ & GB & Dice & small & med. & large & FDG & PSMA & F1 & mL & mL & vs.\ teacher & vs.\ teacher [95\% CI]\\
\midrule
Teacher (ResEnc-L)   & 1.00 & 1.00 & 1.00 & 1.00 & 5.1 & 0.642 & 0.581 & 0.712 & 0.861 & 0.439 & 0.664 & 0.630 & 61.7 & 5.8  & -- & --\\
Taylor-50 (T)        & 0.50 & 0.87 & 1.28 & 1.07 & 3.4 & \textbf{0.645} & 0.535 & \textbf{0.732} & \textbf{0.875} & 0.331 & \textbf{0.655} & \textbf{0.618} & 61.8 & 10.6 & $+0.004$ & $-0.045$ \ci{-0.082}{-0.012}$^\dagger$\\
Taylor-30 (T)        & 0.30 & 0.80 & \textbf{1.48} & \textbf{1.11} & \textbf{3.1} & 0.625 & 0.497 & 0.700 & 0.868 & 0.338 & 0.590 & 0.560 & 64.0 & 14.1 & $-0.017$ & $-0.084$ \ci{-0.124}{-0.050}$^\dagger$\\
Random-50 (T)        & 0.49 & 0.85 & 1.26 & 1.09 & 3.4 & 0.642 & \textbf{0.538} & 0.717 & \textbf{0.875} & \textbf{0.364} & 0.640 & 0.595 & \textbf{60.6} & \textbf{8.7}  & $+0.000$ & $-0.043$ \ci{-0.075}{-0.012}\\
Random-50 scratch    & 0.49 & 0.85 & 1.26 & 1.09 & 3.4 & 0.511 & 0.306 & 0.583 & 0.843 & 0.141 & 0.403 & 0.405 & 76.9 & 38.1 & $-0.130$ & $-0.275$ \ci{-0.325}{-0.227}\\
Uniform-50 scratch   & 0.49 & 0.52 & 1.13 & 1.07 & 4.0 & 0.525 & 0.359 & 0.585 & 0.841 & 0.182 & 0.463 & 0.434 & 80.1 & 29.2 & $-0.116$ & $-0.221$ \ci{-0.273}{-0.172}$^\dagger$\\
\midrule
Uniform-50, full schedule & 0.49 & 0.52 & 1.13 & 1.07 & 4.0 & 0.647 & 0.583 & 0.740 & 0.867 & 0.419 & 0.679 & 0.612 & 59.1 & 6.8 & $+0.005$ & $+0.002$ \ci{-0.035}{+0.039}\\
\bottomrule
\end{tabular}
\end{table*}

\begin{figure}[t]
\centering
\includegraphics[width=0.8\columnwidth]{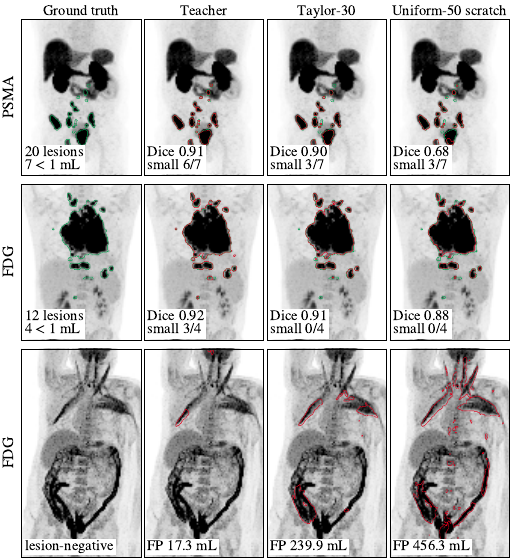}
\caption{Test studies, coronal SUV maximum-intensity projections (window 0--10 PSMA, 0--8 FDG; green: ground truth, red: prediction; ``small'': detected/total lesions $<1$\,mL, from the per-study metrics). Rule-selected after the aggregate results as illustrations, not evidence. Rows 1--2: per tracer, the lesion-positive study with $\ge3$ lesions $<1$\,mL and $|\Delta\text{Dice}|\le0.02$ for Taylor-30 that loses the most small-lesion recall. Row~3: lesion-negative FDG study with the largest FP volume for Uniform-50 scratch (trunk shown).}
\label{fig:qual}
\end{figure}

\section{Results}
\label{sec:results}
Table~\ref{tab:main} and Fig.~\ref{fig:main} summarise the sealed cohort; the teacher reached a Dice of 0.642 and small/medium/large recalls of 0.581/0.712/0.861 (FDG small 0.439, PSMA 0.664).

\finding{Finding 1: pruning keeps Dice and loses small lesions.} Pruning to 50\% and 30\% of the MACs left Dice unchanged within its interval ($+0.004$ \ci{-0.013}{+0.021}; $-0.017$ \ci{-0.036}{+0.002}) yet reduced small-lesion recall by $-0.045$ \ci{-0.082}{-0.012} and $-0.084$ \ci{-0.124}{-0.050} (Holm $p=0.0055$, $<0.001$). Medium ($-0.011$ \ci{-0.042}{+0.019}) and large-lesion recall ($+0.007$ \ci{-0.014}{+0.030}) of Taylor-30 were unchanged; the absolute TMTV error changed by $+2.6$\,mL. The loss concentrated in FDG ($-0.108$ and $-0.102$ from a baseline of 0.439); PSMA lost small lesions only at 30\% ($-0.074$). FP volume on negative studies rose by $+4.8$ and $+8.3$\,mL. At the study level the two metrics disagree: over the 146 positive studies with a small lesion, $\Delta$Dice hardly predicts $\Delta$small recall (Spearman $\rho=0.25$, $0.19$), and under Taylor-30, 13\% of them stay within 0.02 Dice of the teacher while losing small lesions (Fig.~\ref{fig:qual}). The result is stable under any-overlap ($-0.043$/$-0.075$) and IoU$\ge0.25$ ($-0.045$/$-0.102$) matching and under 0.5 or 2\,mL cut-offs, which concentrate the effect below 1\,mL.

\finding{Finding 2: the lost lesions are small and faint.} Teacher-initialised students track the teacher above about 1\,mL and fall below it only for the smallest lesions, where Proposition~1 bounds the Dice response. Uptake matters as much as size: among FDG lesions below 1\,mL with SUV$_{\max}$ below the median (4.1), detection is 0.073 (teacher), 0.034 (Taylor-30) and 0.000 (Uniform-50 scratch), against 0.580, 0.557 and 0.305 above it; PSMA low-uptake rates are 0.481, 0.395 and 0.136. Compression removes first the lesions that are both small and faint, the teacher's own weakest cases, widening an existing weakness rather than creating a new one. Harder failure shows the same gradient at larger amplitude (Uniform-50 scratch: $-0.221$/$-0.126$/$-0.020$ at $-0.116$ Dice; Fig.~\ref{fig:main}b).

\finding{Finding 3: under a short budget, inherited weights matter far more than the selection rule.} At identical layouts, inherited instead of random weights raised small-lesion recall by $+0.232$ \ci{+0.194}{+0.272} ($p<0.001$), Dice by $+0.130$ and lesion F1 by $+0.190$, and cut FP volume on negative studies by $-29.4$\,mL, equally in both tracers; the from-scratch students mark physiological uptake in muscle, brown fat and bowel as tumour (any false positive in 99\% of negative studies for Random-50 scratch vs.\ 74\% for Random-50; Fig.~\ref{fig:qual}, row~3). Given inherited weights, Taylor and random selection did not differ ($-0.003$ \ci{-0.032}{+0.024}, $p=0.65$). Capacity does not explain the gap: the random and uniform layouts keep 0.85 and 0.52 of the parameters, yet both from-scratch students fail alike (0.306 vs.\ 0.359). The claim is scoped to equal, short budgets: the post-hoc full-schedule control ($15\times$ the recovery budget) matched the teacher on every endpoint (small-lesion recall $+0.002$ \ci{-0.035}{+0.039}) and exceeded Taylor-50 by $+0.047$ \ci{+0.016}{+0.082}, at half the MACs and 0.79 of the memory. Inheritance thus appears to buy back training budget rather than add capability the half-size architecture lacks.

\finding{Finding 4: halving the MACs barely shortens a study; memory is the larger gain.} The teacher needed 97\,ms per patch, 3.14\,s of GPU time and 28.7\,s per complete study. Taylor-50 ran $1.28\times$ faster on the GPU but only $1.07\times$ per study, Taylor-30 $1.48\times$ and $1.11\times$, because most study time is CPU-bound preprocessing, resampling and export, untouched by compression; peak GPU memory fell more consistently, by 33\% and 40\%. The uniform student, with 0.52 of the parameters, gained less on the GPU ($1.13\times$) than Taylor-50 with 0.87, plausibly because thin, evenly narrowed layers use the hardware less efficiently: parameters, MACs, runtime and memory are distinct axes.

\section{Discussion and conclusion}
\label{sec:discussion}
\textbf{Why the loss hides.} Compute-aware pruning concentrates on the full-resolution layers, where the MACs are but also where sub-millilitre structures are resolved (Taylor-30 kept 38\% of these channels but 95\% of the deep ones), and Proposition~1 shows that a volume-weighted score can barely register the resulting loss when small lesions are 1.8\% of the volume. The loss was moreover invisible on the 187-study development set ($-0.024$ \ci{-0.072}{+0.021} for Taylor-50) and emerged only on the 304-study test cohort: effects of a few points need several hundred studies.

\noindent
\textbf{What to report, and what to do.} Compressed PET/CT segmenters should be reported with recall stratified by lesion size and tracer, FN and FP volumes, and measured runtime and memory, not Dice and MACs alone; as study time is CPU-dominated, memory reduction is the gain most likely to matter in deployment. When the recovery budget is a small fraction of the original training, inherited initialisation should be the default and the selection criterion is secondary, consistent with~\cite{liu2019} once budget is accounted for; where budget allows, a fully trained compact network preserved small lesions as well as the teacher. \textbf{Limitations.} One architecture, dataset and GPU type, one or two seeds per student, KD in every student, a single-seed post-hoc control; the findings are specific to one segmenter, the evaluation they call for is not.
\small
\vspace{-0.4cm}
\section{Compliance with ethical standards}
Retrospective study on open-access data~\cite{gatidis2022,jeblick2026,fdat2026}; no ethical approval was required per the data licence. 
\vspace{-0.4cm}
\section{Acknowledgments}

AI Usage: Claude Opus (Anthropic) was used to assist with language editing and manuscript formatting. The authors reviewed the final manuscript and take full responsibility for its content.

\bibliographystyle{IEEEbib}
\bibliography{refs}

\end{document}